\documentclass[conference]{IEEEtran}
\IEEEoverridecommandlockouts
\usepackage{cite}
\usepackage{makecell}
\usepackage{url}
\usepackage{amsmath,amssymb,amsfonts}
\usepackage{algorithmic}
\usepackage{graphicx}
\usepackage{textcomp}
\usepackage{booktabs}
\usepackage{xcolor}
\usepackage{dblfloatfix}
\def\BibTeX{{\rm B\kern-.05em{\sc i\kern-.025em b}\kern-.08em
    T\kern-.1667em\lower.7ex\hbox{E}\kern-.125emX}}
\begin{document}

\title{Improving Human Traversal-Time Prediction by Learning Context-Dependent Walking Speed Dynamics\\

\thanks{This work is supported by the Office of Naval Research (award N00014-24-1-2003). The views and conclusions contained in this document are those of the authors and should not be interpreted as representing the official policies, either expressed or implied of ONR.}
\thanks{Corresponding author: Ehsan T.~Esfahani (\texttt{ehsanesf@buffalo.edu}).}
}

\author{
\IEEEauthorblockN{Kristian Dalland}
\IEEEauthorblockA{\textit{Dep. of Mechanical \& Aerospace Eng.} \\
\textit{University at Buffalo} \\
Buffalo, NY, USA}
\and
\IEEEauthorblockN{Chen Wang}
\IEEEauthorblockA{\textit{Dep. of Computer Science and Eng.} \\
\textit{University at Buffalo} \\
Buffalo, NY, USA}
\and
\IEEEauthorblockN{Karthik Dantu}
\IEEEauthorblockA{\textit{Dep. of Computer Science and Eng.} \\
\textit{University at Buffalo} \\
Buffalo, NY, USA}
\and
\IEEEauthorblockN{Souma Chowdhury}
\IEEEauthorblockA{\textit{Department of Mechanical and Aerospace Engineering} \\
\textit{University at Buffalo} \\
Buffalo, NY, USA}
\and
\IEEEauthorblockN{Ehsan T.~Esfahani}
\IEEEauthorblockA{\textit{Department of Mechanical and Aerospace Engineering} \\
\textit{University at Buffalo} \\
Buffalo, NY, USA}

}



\maketitle

\begin{abstract}
Reliable estimation of hiking traversal time is essential for operational planning, fatigue mitigation, and time-critical field activities, yet prevailing methods typically emphasize environmental characteristics while overlooking changes in human performance over extended movement. This paper builds upon a hybrid human traversal framework that models both terrain-dependent metabolic cost and internal energy-reserve dynamics by introducing a learned mechanism for predicting preferred walking speed from recent traversal context. The resulting model adjusts pacing continuously in response to accumulated exertion and recovery while preserving physically grounded timing behavior.
We evaluate the proposed approach on 1,616 publicly available GPS-tracked hikes and compare it against widely used environment-driven hiking-time formulations and a constant-pace hybrid baseline. Results show that the learned preferred-speed augmentation substantially improves agreement with observed walking-speed profiles while maintaining traversal-time accuracy comparable to the baseline hybrid model. A duration-dependent analysis reveals that constant-speed assumptions remain adequate for short hikes, but that dynamic speed modeling yields statistically significant and practically meaningful reductions in traversal-time error for longer hikes as cumulative fatigue effects dominate.


\end{abstract}


\section{Introduction}
Human traversal time is often modeled as a simple function of distance or terrain grade, yet in practice it is governed by a preferred walking speed that evolves with fatigue, intent, and environmental context. Accurate traversal time prediction is therefore critical in time-sensitive scenarios such as search and rescue, disaster response, and military patrols, where planning depends on predictive fidelity.

An important limitation arises when traversal time is inferred solely by integrating a predicted walking-speed profile. Early overestimation of speed can be offset by later underestimation, yielding an accurate total traversal time despite substantial local errors in pacing. This compensation masks discrepancies in intermediate arrival times and can lead to divergence between predicted and actual progress along the route, limiting applicability in scenarios that require presence at specific locations at prescribed times. Accurate end-to-end timing alone therefore does not guarantee physiologically or behaviorally plausible traversal dynamics.

Accurate speed profiles enforce local and contextual correctness, enabling reliable task allocation, fatigue prediction \cite{baghdadi2018gaitfatigue,baghdadi2021workerfatigue} and  fatigue-aware recovery scheduling\cite{XU2021}, and identification of operational risks and bottlenecks \cite{petzoldt2023review,you2025human,rabat2025fatigue}. Speed dynamics are also essential for energy expenditure modeling, as movement speed directly governs metabolic cost and future performance. While total traversal time may be predicted accurately, unrealistic speed profiles can produce erroneous energy depletions. Together, traversal time, energy cost, and speed profile form interdependent components of human course-of-action planning in high-stakes, multi-operator environments.

Studies have long shown that preferred walking behavior reflects energetic optimality rather than static pacing. Carlisle et al.~\cite{carlisle2023optimization} demonstrated that walking speed trajectories emerge from a trade-off between time and energy expenditure, producing time-varying speeds rather than steady locomotion. Related work has shown that naturally preferred walking speeds in humans and animals are better explained by minimizing total metabolic cost per unit distance than by formulations based on net energetic cost relative to rest~\cite{srinivasan2009optimal}. These findings suggest that preferred speed is inherently context-dependent and history-aware.

Despite these insights, many travel-rate and traversal-time models predict motion primarily as a function of terrain slope \cite{campbell2022crowdsourced,tobler1993three,irmischer2018speed,wood2023hiking,naismith1892rule}. While slope-based formulations can yield reasonable aggregate time estimates in structured or urban settings \cite{aghabayk2021slope}, they fail to capture the transient adaptations and local variability that govern real walking speed profiles, particularly in unstructured environments such as search and rescue, military operations, and wildland fire response. Empirical correction factors improve aggregate performance \cite{tobler1993three,irmischer2018speed,wood2023hiking} but remain coarse approximations that obscure fatigue and intent-driven speed dynamics.

Our prior work~\cite{dalland2025hhm} introduced a hybrid human traversal model that couples terrain-based metabolic expenditure with fatigue accumulation dynamics to predict traversal time and energy cost. While that formulation achieved strong agreement in total traversal time, it relied on a constant target hiking speed set to an average hiking pace (~4 km/h), resulting in poor agreement with observed walking-speed profiles. This limitation highlights a gap between accurate end-to-end timing and behaviorally faithful locomotion modeling.

\begin{figure}[t]
    \centering
    \includegraphics[width=1\linewidth]{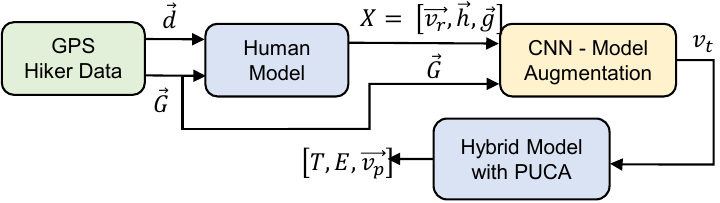}
    \caption{Overview of the proposed framework. A hybrid human model estimates terrain-dependent energy expenditure and fatigue states $(h, g)$ from traversal and environmental inputs. These are used by a CNN to predict preferred target speed $v_t$ from recent traversal context $G$. The predicted speed is integrated through a power-utilization consistency adjustment (PUCA), producing physically consistent walking-speed profiles $(v_p)$ and traversal-time $(T)$ and energy-expenditure $(E)$ estimates.}
    \label{fig:framework}
\end{figure}

In this paper, we address this gap by augmenting the hybrid human model with a learned, context-conditioned preferred walking speed estimated from short-horizon traversal history. An overview of the proposed framework is shown in Fig.~\ref{fig:framework}. The hybrid model is first applied to GPS hiking trajectories~\cite{hikerorg2025} using observed speeds to infer fatigue-related internal states alongside trajectory data. These augmented sequences are then used to train a lightweight convolutional neural network that predicts preferred walking speed from recent terrain, motion, and internal-state context. The predicted speed is integrated with reserve-aware energetic constraints to generate dynamically consistent speed profiles while preserving physically grounded traversal-time behavior. The proposed approach is evaluated by jointly assessing local speed fidelity and traversal-time accuracy across hikes of varying duration, revealing when and why dynamic speed modeling yields meaningful benefits.

\section{Methodology}

Our methodology combines a physically grounded human traversal model with a data-driven preferred walking speed estimator to capture time-varying locomotion behavior. Our previous hybrid human traversal model~\cite{dalland2025hhm} is used to estimate energetic demand and internal fatigue-related state along a route, providing physiologically grounded context for learning. This model is then augmented with a lightweight neural network that predicts preferred walking speed from short-horizon traversal history. The resulting framework preserves physically consistent traversal-time behavior while improving fidelity of local walking-speed dynamics. We conclude by describing the training procedure and data preparation used to support learning and evaluation.

\subsection{Preferred Speed Estimation via Short-Horizon Context}

Our previous hybrid human traversal model~\cite{dalland2025hhm} provides a physically grounded representation of human time of hike prediction by combining terrain-dependent energy expenditure \cite{pandolf1977energy} with a dynamic model of internal energy reserves \cite{weigend2023hydraulic}. The model assumes an intended constant walking speed along a route, independent of local terrain variation. At each path segment, energy expenditure is computed at this intended target speed using local trail information, including terrain slope, surface condition, body mass, and carried load. In parallel, a fatigue model tracks the availability of fast and slow energy reserves over time. When the energetic demand required to maintain the intended speed exceeds the available reserves, the model computes the maximum viable walking speed consistent with the current internal fatigue state using the Pandolf--Santee \cite{pandolf1977energy} formulation. This mechanism allows walking speed to adapt implicitly to fatigue and terrain while preserving physically consistent traversal-time behavior. The design of this system is primarily aimed at achieving more accurate end-to-end traversal time prediction, rather than reproducing detailed walking-speed profiles. In the present work, the hybrid model is used solely to generate fatigue-aware internal state estimates that condition the learned preferred walking speed model; full details are provided in~\cite{dalland2025hhm}.

\begin{figure}
    \centering
    \includegraphics[width=1\linewidth]{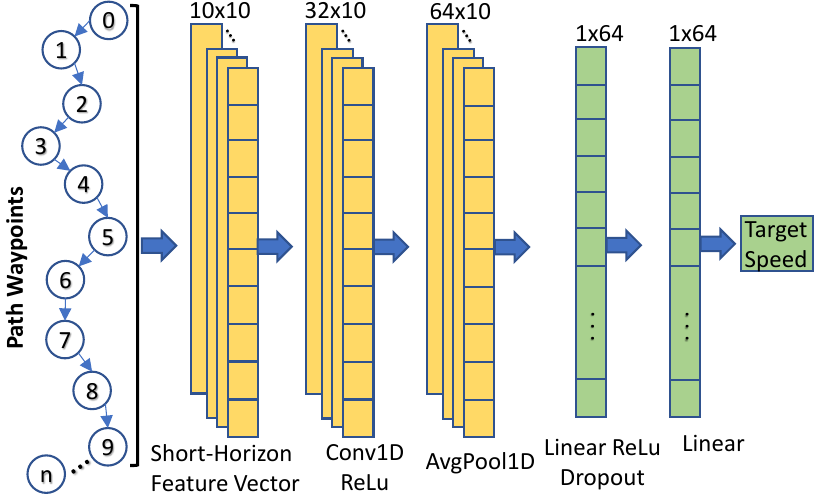}
    \caption{Convolutional neural network architecture for preferred hiking speed estimation from short-horizon traversal context.}
    \label{fig:CNN}
\end{figure}

To capture preferred walking-speed dynamics beyond energetic feasibility alone, we augment the hybrid model with a learned estimator operating on short temporal horizons. As illustrated in Fig.~\ref{fig:CNN}, preferred walking speed is predicted using a lightweight one-dimensional convolutional neural network (1D-CNN) that processes recent traversal context.

The network accepts inputs of shape $(B, C, T)$, where $B$ is the batch size, $T=10$ denotes a sliding window of recent path waypoints, and $C=10$ channels encode five primary features and their corresponding temporal differences. The network outputs a single scalar representing the preferred walking speed for the subsequent timestep.

The five primary input features are:

i) \textit{Progress}: normalized traversal progress, defined as the current waypoint index divided by the total number of waypoints.
ii) \textit{Terrain Grade}: $\vec{G}$ a sequence of recently traversed terrain slopes.
iii) \textit{Fast Reserve }: $\vec{h}$ the fill level of the fast energy reservoir from the hybrid fatigue model.
iv) \textit{Slow Reserve}: $\vec{g}$ the fill level of the slow energy reservoir.
v) \textit{Walking Speed}: $\vec{v}$ a sequence of previously computed walking speeds, with the initial horizon seeded using a nominal hiking speed of approximately 4~km/h.

The remaining five channels correspond to temporal differences of these features, capturing short-horizon trends in terrain difficulty, fatigue evolution, and pacing behavior. This representation provides local dynamic context while avoiding the need for long-term memory.

Feature extraction is performed using two stacked 1D convolutional layers with kernel size 3 and ReLU activations, mapping the input channels to 32 and then 64 latent feature maps. An adaptive average pooling operation removes dependence on horizon length and produces a fixed-dimensional embedding. This embedding is passed to a fully connected regression head with dropout regularization to generate the preferred walking speed estimate. One-dimensional convolutions offer an efficient means of modeling local temporal structure without the computational overhead of recurrent architectures~\cite{kiranyaz20211d,tang2020rethinking}.

\paragraph{Power-Utilization Consistency Adjustment}

While the learned preferred-speed model captures the temporal structure and dynamic variation of observed walking speeds, we observed a systematic negative bias in its predictions, particularly in segments where substantial energetic capacity remains available. In these cases, the predicted speed reflects relative fluctuations accurately but underutilizes the available power estimated by the fatigue model.

To address this behavior, we introduce a simple consistency adjustment that enforces a minimum level of power utilization when sufficient energetic reserve is available. At each timestep, the metabolic power associated with the predicted walking speed is computed using the same energy-expenditure formulation employed by the hybrid model. If the available power estimated by the fatigue model exceeds this predicted demand by a specified margin and the predicted speed utilizes less than a fixed fraction of the available power, the walking speed is multiplicatively increased by a constant factor.
This adjustment is applied only when sufficient reserve is present and does not affect predictions under energetically constrained conditions. The correction preserves the learned temporal structure of the speed profile while preventing persistent underuse of available energetic capacity.

\subsection{Model Training and Data Preparation}

Model training and evaluation are conducted using a curated dataset of 1{,}616 publicly available GPS hiking trajectories obtained from~\cite{hikerorg2025}, spanning Germany, Austria, Italy, and Switzerland. The dataset comprises over 20{,}000~km of hiking distance and approximately 7{,}500~hours of recorded activity. To ensure continuous and well-defined paths while preserving meaningful variability, we restrict the analysis to hikes classified as T2 by the Swiss Alpine Club.

Trajectory preprocessing is designed to support learning of local walking-speed dynamics rather than aggregate traversal time. Traces exhibiting large temporal gaps, abrupt spatial jumps, or implausible segment speeds were excluded. Hikes with mean walking speeds outside the range 0.5--1.7~m/s were removed, maintaining conservative bounds below the walk--run transition~\cite{neal2000transitionwalkrun}.

All trajectories were resampled to a fixed spatial resolution of 10~m. Latitude, longitude, and timestamps were linearly interpolated between recorded GPS fixes, with the first and last timestamps anchored to the original device readings to preserve total hike duration. Elevation values were assigned using the Copernicus GLO-30 digital elevation model~\cite{esa2021copdem}, following~\cite{wood2023hiking}. This resampling yields consistent, high-resolution spatiotemporal profiles for short-horizon speed modeling. 

Additionally, periods of rest were identified and excluded to isolate continuous walking behavior. Rest was flagged when speed fell below 0.2~m/s on moderate grades and below 0.05~m/s on steeper terrain, following~\cite{campbell2022crowdsourced,prisner2023hikingformulas}. Removing rest segments prevents near-zero velocities from distorting learned speed dynamics.

Because carried load is not available in public GPS traces, a duration-dependent load proportional to body mass was assigned to approximate energetic demand. Short-, medium-, and long-duration hikes were assigned loads corresponding to 2\%, 10\%, and 15\% of body weight, respectively, consistent with recreational hiking guidelines~\cite{pasteris_pack_weight_rei}.

Short-horizon temporal windows were extracted from the processed trajectories to form training samples, with each window encoding recent motion, terrain, and fatigue-related context. Hikes were split into disjoint training, validation, and test sets using a 50\% / 25\% / 25\% split performed at the hike level, preventing information leakage across sets.




\begin{figure*}[t]
    \centering
        \includegraphics[width=0.85\linewidth]{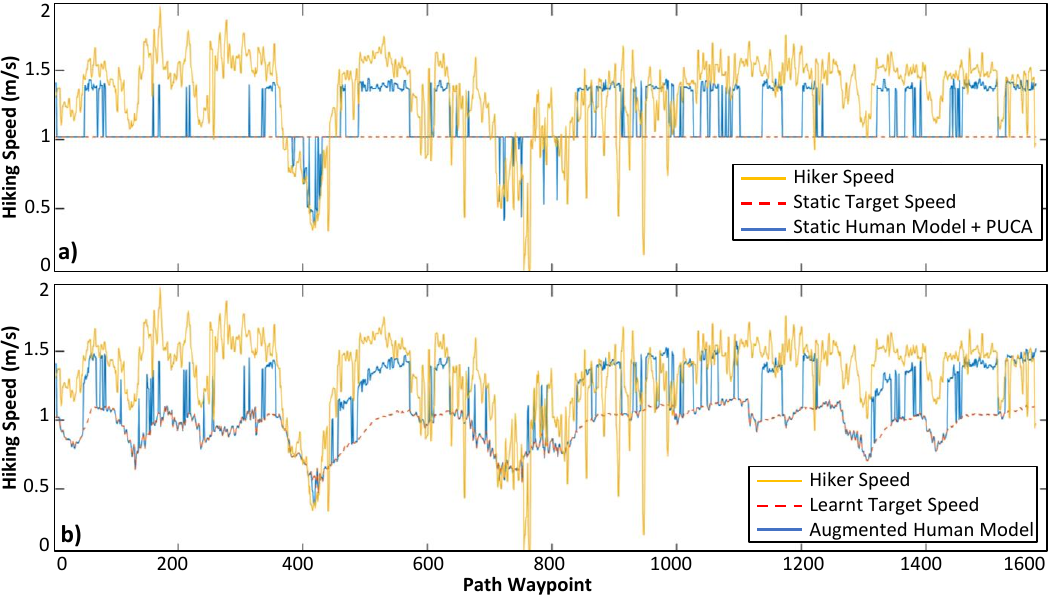}
    \caption{Speed profile for a representative hike. (a) Constant target-speed formulation with adaptive regulation through fatigue dynamics and PUCA constraints. (b) Learned target-speed formulation using CNN augmentation, capturing pacing dynamics with residual regulation via fatigue and PUCA.}
    \label{fig:profile}
\end{figure*}

\section{Results \& Discussion}

To provide mechanistic insight into the behavior of the proposed framework, Fig. \ref{fig:profile} illustrates the predicted speed profile for a representative hike. The raw, unfiltered hiker speed estimated from GPS data is shown in orange, while the dashed line denotes the target speed ($v_T$) provided as input to the final Hybrid Human Model + PUCA.

In Fig. \ref{fig:profile}a, the target speed is prescribed as a constant value. Based on the predicted internal fatigue states of the Hybrid Human Model, this target speed is adaptively reduced when the estimated energy demand exceeds available reserves, or increased when the available energy is not being sufficiently utilized, subject to the PUCA constraints.
Fig. \ref{fig:profile}b presents the same hike under the learned target-speed formulation, where $v_T$ is inferred using the CNN-based augmentation model. In this case, the learned model captures the temporal and spatial dynamics of human pacing more effectively, while residual offsets are further regulated through the fatigue dynamics and PUCA constraints.

\subsection{Statistical Analysis Framework}

Shapiro--Wilk tests revealed that the distributions of predicted velocities, traversal times, and their associated error measures deviate significantly from normality. As a result, the assumptions required for parametric hypothesis testing are violated. Accordingly, all statistical comparisons were conducted using paired Wilcoxon signed-rank tests, which explicitly account for within-hike pairing across models without assuming normality. To complement hypothesis testing, Cliff’s delta was used to quantify effect size and assess the practical relevance of observed differences. This combined framework enables joint interpretation of statistical detectability and magnitude of improvement.

\subsection{Speed Profile Prediction}
Table~\ref{tab:SpeedRes} reports the mean absolute percentage error (MAPE) of predicted walking speed for all methods, along with the Jensen--Shannon (JS) divergence between predicted and observed speed distributions, aggregated across hike types. Hikes are grouped by duration into three categories: short hikes ($<$2.9~hrs, $n=108$), medium hikes (2.9–4.5~hrs, $n=167$), and long hikes (4.5–10~hrs, $n=132$).

The Augmented human model achieves the lowest speed MAPE in every duration category, with paired Wilcoxon tests indicating that all baseline methods (Static Human Model, IC \cite{irmischer2018speed}, Tobler \cite{tobler1993three}) exhibit significantly higher speed error across all strata (p-value$<$1e-3). It highlights the benefit of incorporating short-horizon contextual information for local speed prediction.
\begin{table}[]
    \centering
        \caption{Speed prediction performance across hike durations, measured by MAPE and distributional similarity (JS divergence). \textbf{Best results are shown in bold}.}

\includegraphics[]{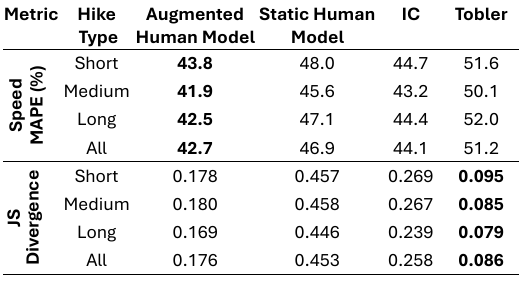}
    \label{tab:SpeedRes}
\end{table}


While speed MAPE emphasizes point-wise accuracy, it does not capture how well global speed characteristics are preserved. To assess distributional fidelity, Table~\ref{tab:SpeedRes} also reports JS divergence between predicted and observed speed distributions, where lower values indicate closer agreement. Under this metric, the Tobler formulation achieves the lowest JS divergence across all hike durations, despite exhibiting substantially higher point-wise error. This contrast highlights that matching global speed distributions alone is insufficient for accurately reproducing local speed dynamics along a trajectory.
These findings show that speed-profile evaluation requires both local accuracy and distributional alignment, and that gains in one do not imply gains in the other. The implications of this distinction are examined through traversal-time prediction.


\subsection{Traversal-Time Prediction Accuracy}

Traversal-time prediction performance was evaluated using mean absolute percentage error (MAPE) and Lin’s concordance correlation coefficient (CCC). Table~\ref{tab:mae_durations} summarizes traversal-time MAPE by hike duration. Across all hikes, both hybrid formulations substantially outperform the IC and Tobler baselines, confirming the value of energetically grounded modeling for traversal-time estimation.

\begin{table}[b]

\centering
\caption{Traversal time prediction accuracy measured by MAPE across hike durations. IC and Tobler differ significantly from the Augmented model under paired Wilcoxon signed-rank testing ($p < 10^{-3}$). \textbf{Best results are shown in bold.}}
\label{tab:time_mae_sig_twocol}
\begin{tabular}{lcccc}
Hike Type 
& \makecell[c]{Augmented\\Human Model} 
& \makecell[c]{Static\\Human Model} 
& IC 
& Tobler \\
\midrule
Short Hikes& 19.779 & \textbf{16.522}& 27.421& 36.113\\
Medium Hikes& \textbf{14.232} & 14.867& 19.042& 25.639\\
Long Hikes & \textbf{14.084} & 16.305 & 18.737& 25.582\\
All Hikes & 15.704 & \textbf{15.306}& 21.266& 28.418\\
\bottomrule
\label{tab:mae_durations}
\end{tabular}
\end{table}

Notably, differences between the two hybrid models depend strongly on hike duration. For short hikes, the static Human Model achieves slightly lower or comparable traversal-time MAPE relative to the Augmented model, indicating that constant-speed assumptions remain sufficient over limited horizons. In contrast, for medium and long hikes, the Augmented model consistently yields lower traversal-time MAPE, reflecting the cumulative benefit of improved local speed prediction as traversal duration increases.

Paired Wilcoxon signed-rank tests comparing the Augmented and Static Human Model were performed. No statistically significant differences are observed for short and medium hikes, nor when all hikes are considered jointly ($p>0.05$). A statistically significant difference emerges only for long hikes ($p-value=0.039$), suggesting that discrepancies in local speed modeling accumulate into meaningful timing differences over extended traversals.

\begin{figure}[h]
    \centering
    \includegraphics[trim={0.85cm 0.4cm 1cm 0.5cm},clip, width=0.9\linewidth]{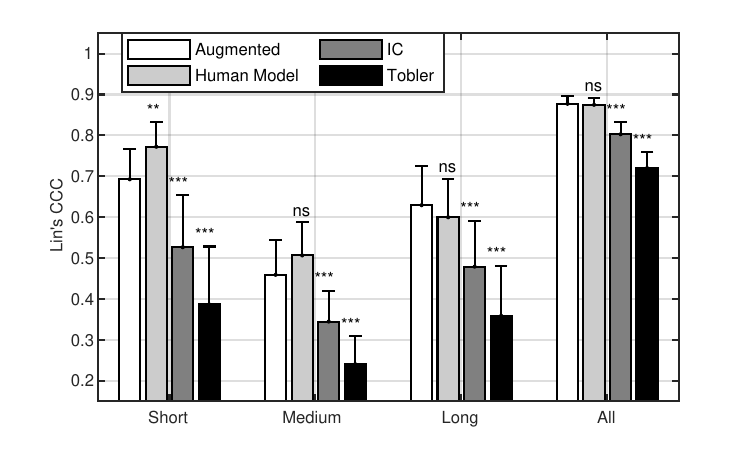}
\caption{Lin's concordance correlation coefficient (CCC) for traversal-time prediction across hike-duration categories. Significance levels above each bar indicate bootstrap pairwise comparisons against the Augmented Human Model (NS: $p \geq 0.05$; *: $p<0.05$; **: $p<0.01$; ***: $p<0.001$).}
    \label{fig:CCC}
\end{figure}

Traversal-time agreement is further summarized in Fig.~\ref{fig:CCC}, which reports Lin’s concordance correlation coefficient by hike duration. Both hybrid models exhibit comparable concordance across almost all duration categories, with no statistically significant differences detected via paired bootstrap testing outside the short duration subset. In contrast, both hybrid formulations achieve substantially higher concordance than baseline methods, particularly for medium and long hikes, indicating superior global timing consistency at the individual-hike level.

\subsection{Duration-Dependent Performance Transition and Change-Point Analysis}

\begin{figure}[t]
    \centering
    \includegraphics[width=1\linewidth]{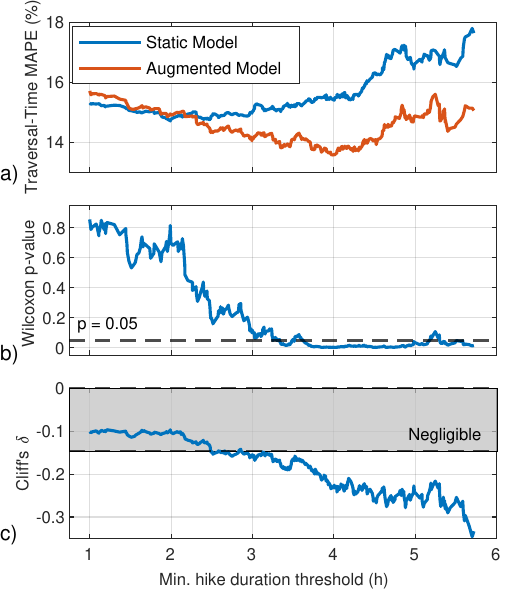}
    \caption{Duration-dependent comparison of traversal-time prediction performance between the Augmented and Static Human Models. (a) MAPE computed over progressively longer-duration subsets. (b) Paired Wilcoxon signed-rank test p-values as a function of the minimum hike duration threshold. 
(c) Corresponding effect size (Cliff’s delta), indicating a transition from negligible to medium practical improvement for long hikes.}
    \label{fig:duration_transition}
\end{figure}

To explicitly characterize how traversal duration mediates the relative performance of the two hybrid models, we conducted a duration-dependent tail analysis. Hikes were first ranked by total duration. For each starting index $i$, traversal-time MAPE was recomputed over the subset $\{i,\dots,N\}$, subject to a minimum subset size of 50 hikes. For each subset, paired Wilcoxon signed-rank tests and Cliff’s delta were computed to compare the Augmented and static Human models.
Fig.~\ref{fig:duration_transition} summarizes the results of this analysis. Fig.~\ref{fig:duration_transition}(a) shows mean traversal-time MAPE for both models as a function of the duration threshold. As progressively shorter hikes are excluded, the static Human Model exhibits increasing error, whereas the Augmented model maintains lower MAPE for longer-duration subsets. Fig.~\ref{fig:duration_transition}(b) reports the corresponding Wilcoxon p-values, revealing that statistically significant differences emerge at approximately hikes of 200 minutes long ($i \approx 150$) and persist thereafter. Fig.~\ref{fig:duration_transition}(c) shows Cliff’s delta as a function of time (also $i$), indicating a smooth transition from a small effect for short hikes ($\delta \approx -0.1$) to a medium practical effect for long hikes ($\delta \approx -0.3$).

Importantly, the gradual increase in effect size explains the emergence and persistence of statistical significance observed earlier. Rather than indicating an abrupt regime change, this analysis reveals a progressive transition consistent with the accumulation of fatigue and energy constraints over long traversal horizons.

\section{Conclusion}

This work investigated the role of walking-speed dynamics in human traversal-time prediction, distinguishing between accurate local speed modeling and end-to-end timing performance. While prior hybrid human models focused on total traversal time using simplified pacing assumptions, they were not designed to capture the dynamics of intended walking speed. To address this gap, we introduced a learned, context-conditioned target speed embedded within a reserve-aware, physically grounded energetic framework.

Our results show that improvements in local speed prediction do not uniformly translate to traversal-time accuracy. For short hikes, constant-speed assumptions remain adequate. However, for longer traversals, where fatigue accumulation and energy constraints dominate, dynamic speed modeling becomes critical. In these regimes, the proposed approach yields statistically significant reductions in traversal-time error, demonstrating that speed-profile fidelity and traversal-time accuracy are related but distinct objectives.

This study is limited by the use of GPS-only data, requiring fatigue and energy reserves to be inferred rather than directly measured, and by heuristic approximations of carried load and individual anthropometrics. 
Future work will focus on integrating power-utilization consistency directly into the learning architecture, either through differentiable energetic constraints or multi-task formulations. Incorporating richer contextual and physiological information offers a path toward fully adaptive and personalized traversal-time prediction in extended human–environment interaction scenarios.

\bibliographystyle{ieeetr}
\bibliography{ref2}

@article{baghdadi2018gaitfatigue,
  author  = {A. Baghdadi and F. M. Megahed and E. T. Esfahani and L. A. Cavuoto},
  title   = {A machine learning approach to detect changes in gait parameters following a fatiguing occupational task},
  journal = {Ergonomics},
  volume  = {61},
  number  = {8},
  pages   = {1116--1129},
  year    = {2018}
}

@article{baghdadi2021workerfatigue,
  author  = {A. Baghdadi and L. A. Cavuoto and A. Jones-Farmer and S. E. Rigdon and E. T. Esfahani and F. M. Megahed},
  title   = {Monitoring worker fatigue using wearable devices: A case study to detect changes in gait parameters},
  journal = {Journal of Quality Technology},
  volume  = {53},
  number  = {1},
  pages   = {47--71},
  year    = {2021}
}

@article{campbell2022crowdsourced,
  author  = {M. J. Campbell and P. E. Dennison and M. P. Thompson},
  title   = {Predicting the variability in pedestrian travel rates and times using crowdsourced {GPS} data},
  journal = {Computers, Environment and Urban Systems},
  volume  = {97},
  pages   = {101866},
  year    = {2022}
}

@misc{tobler1993three,
  author       = {W. Tobler},
  title        = {Three Presentations on Geographical Analysis and Modeling: Non-Isotropic Geographic Modeling; Speculations on the Geometry of Geography; and Global Spatial Analysis (93--1)},
  year         = {1993},
}

@article{irmischer2018speed,
  author  = {I. J. Irmischer and K. C. Clarke},
  title   = {Measuring and modeling the speed of human navigation},
  journal = {Cartography and Geographic Information Science},
  volume  = {45},
  number  = {2},
  pages   = {177--186},
  year    = {2018}
}

@article{wood2023hiking,
  author  = {A. Wood and W. Mackaness and T. I. Simpson and J. D. Armstrong},
  title   = {Improved prediction of hiking speeds using a data driven approach},
  journal = {PLOS One},
  volume  = {18},
  number  = {12},
  pages   = {e0295848},
  year    = {2023}
}

@article{naismith1892rule,
  author  = {W. W. Naismith},
  title   = {Cruach Ardran, Stobinian, and Ben More},
  journal = {Scottish Mountaineering Club Journal},
  volume  = {2},
  pages   = {135--136},
  year    = {1892}
}

@article{aghabayk2021slope,
  author  = {K. Aghabayk and N. Parishad and N. Shiwakoti},
  title   = {Investigation on the impact of walkways slope and pedestrians' physical characteristics on pedestrians' normal walking and jogging speeds},
  journal = {Safety Science},
  volume  = {133},
  pages   = {105012},
  year    = {2021}
}

@inproceedings{dalland2025hhm,
  title = {Hybrid Human Model for Time of Hike Prediction},
  url = {http://dx.doi.org/10.1109/EMBC58623.2025.11253206},
  doi = {10.1016/j.ejor.2021.03.036},
  booktitle = {2025 47th Annual International Conference of the IEEE Engineering in Medicine and Biology Society (EMBC)},
  publisher = {IEEE},
  author = {Dalland,  Kristian and Wang,  Chen and Dantu,  Karthik and Chowdhury,  Souma and Esfahani,  Ehsan T},
  year = {2025},
  month = jul,
  pages = {1--6}
}

@article{pandolf1977energy,
  author  = {K. B. Pandolf and B. Givoni and R. F. Goldman},
  title   = {Predicting energy expenditure with loads while standing or walking very slowly},
  journal = {Journal of Applied Physiology},
  volume  = {43},
  number  = {4},
  pages   = {577--581},
  year    = {1977}
}

@article{weigend2023hydraulic,
  author  = {F. C. Weigend and D. C. Clarke and O. Obst and J. Siegler},
  title   = {A hydraulic model outperforms work-balance models for predicting recovery kinetics from intermittent exercise},
  journal = {Annals of Operations Research},
  volume  = {325},
  number  = {1},
  pages   = {589--613},
  year    = {2023}
}

@misc{hikerorg2025,
  author       = {{Hikr.org}},
  title        = {Hiking and Mountains},
  howpublished = {[Online]. Available: \url{https://www.hikr.org}},
  note         = {[Accessed: Feb. 9, 2025]}
}

@incollection{neal2000transitionwalkrun,
  author    = {A. J. Hanna and B. Abernethy and R. J. Neal and R. J. Burgess-Limerick},
  title     = {Triggers for the transition between human walking and running},
  booktitle = {Energetics of Human Activity},
  editor    = {W. A. Sparrow},
  pages     = {124--164},
  publisher = {Human Kinetics},
  address   = {Champaign, IL},
  year      = {2000}
}

@misc{esa2021copdem,
  author       = {{European Space Agency (ESA)}},
  title        = {Copernicus {DEM} {GLO}-30},
  year         = {2021},
  howpublished = {[Online]. Available: \url{https://spacedata.copernicus.eu}},
  note         = {Copernicus Programme digital elevation model (30 m). [Accessed: Nov. 30, 2025]}
}

@article{prisner2023hikingformulas,
  author  = {E. Prisner and P. Sui},
  title   = {Hiking-time formulas: A review},
  journal = {Cartography and Geographic Information Science},
  volume  = {50},
  number  = {4},
  pages   = {421--432},
  year    = {2023}
}

@misc{pasteris_pack_weight_rei,
  author       = {J. Pasteris},
  title        = {How Much Should Your Pack Weigh?},
  howpublished = {[Online]. Available: \url{https://www.rei.com/learn/expert-advice/backpacking-weight.html}},
  note         = {REI Expert Advice, REI Co-op. [Accessed: Nov. 9, 2025]}
}

@article{carlisle2023optimization,
  title   = {Optimization of energy and time predicts dynamic speeds for human walking},
  author  = {Carlisle, Rebecca E. and Kuo, Arthur D.},
  journal = {eLife},
  volume  = {12},
  pages   = {e81939},
  year    = {2023}
}

@article{srinivasan2009optimal,
  title   = {Optimal speeds for walking and running, and walking on a moving walkway},
  author  = {Srinivasan, Manoj},
  journal = {Chaos},
  volume  = {19},
  number  = {2},
  pages   = {026112},
  year    = {2009}
}

@article{kiranyaz20211d,
  title   = {1D convolutional neural networks and applications: A survey},
  author  = {Kiranyaz, Serkan and Avci, Onur and Abdeljaber, Osama and Ince, Turker and Gabbouj, Moncef and Inman, Daniel J.},
  journal = {Mechanical Systems and Signal Processing},
  volume  = {151},
  pages   = {107398},
  year    = {2021}
}

@article{petzoldt2023review,
  title={Review of task allocation for human-robot collaboration in assembly},
  author={Petzoldt, Christoph and Harms, Matthias and Freitag, Michael},
  journal={International Journal of Computer Integrated Manufacturing},
  volume={36},
  number={11},
  pages={1675--1715},
  year={2023},
  publisher={Taylor \& Francis}
}

@article{you2025human,
  title={A human digital twin approach for fatigue-aware task planning in human-robot collaborative assembly},
  author={You, Yingchao and Cai, Boliang and Pham, Duc Truong and Liu, Ying and Ji, Ze},
  journal={Computers \& Industrial Engineering},
  volume={200},
  pages={110774},
  year={2025},
  publisher={Elsevier}
}

@article{rabat2025fatigue,
  title={Fatigue and management of warfighter mental endurance},
  author={Rabat, Arnaud and Van Cutsem, J and Marcora, SM and Lambert, A and Markwald, R and Kubala, AG and Friedl, KE},
  journal={BMJ Mil Health},
  year={2025},
  publisher={British Medical Journal Publishing Group}
}

@article{XU2021,
title = {Fatigue, personnel scheduling and operations: Review and research opportunities},
journal = {European Journal of Operational Research},
volume = {295},
number = {3},
pages = {807--822},
year = {2021},
issn = {0377-2217},
doi = {doi.org/10.1016/j.ejor.2021.03.036},
url = {https://www.sciencedirect.com/science/article/pii/S0377221721002629},
author = {Shuling Xu and Nicholas G. Hall}
}

@article{tang2020rethinking,
  title={Rethinking 1d-cnn for time series classification: A stronger baseline},
  author={Tang, Wensi and Long, Guodong and Liu, Lu and Zhou, Tianyi and Jiang, Jing and Blumenstein, Michael},
  journal={arXiv preprint arXiv:2002.10061},
  pages={1--7},
  year={2020}
}

\end{document}